\PassOptionsToPackage{table}{xcolor}
\documentclass{article}
\usepackage{preprint,times}

\usepackage[T1]{fontenc}
\usepackage[utf8]{inputenc}
\usepackage{amsmath,amssymb}
\usepackage{graphicx}
\usepackage{booktabs}
\usepackage{array}
\usepackage{float}
\usepackage{multirow}
\usepackage{xcolor}
\definecolor{ctInk}{HTML}{1E293B}
\definecolor{ctInkTwo}{HTML}{334155}
\definecolor{ctMuted}{HTML}{64748B}
\definecolor{ctRule}{HTML}{CBD5E1}
\definecolor{ctGrid}{HTML}{E2E8F0}
\definecolor{ctSand}{HTML}{FAF8F5}
\definecolor{ctSandTwo}{HTML}{F3EFE8}
\definecolor{ctSandStroke}{HTML}{D9D2C5}
\definecolor{ctBase}{HTML}{8A94A6}
\definecolor{ctCone}{HTML}{C2410C}
\definecolor{ctCap}{HTML}{4338CA}
\definecolor{ctLlb}{HTML}{B8860B}
\definecolor{ctCdt}{HTML}{0F766E}
\definecolor{ctCdtTint}{HTML}{DDF0EC}
\definecolor{ctConeTint}{HTML}{FBE9E1}
\definecolor{ctCapTint}{HTML}{E9E8FA}
\definecolor{ctLlbTint}{HTML}{F6EED9}
\definecolor{ctBaseTint}{HTML}{EEF0F4}
\definecolor{ctErr}{HTML}{E11D48}
\definecolor{ctErrTint}{HTML}{FFE4E6}
\definecolor{ctGold}{HTML}{059669}
\definecolor{ctGoldTint}{HTML}{D1FAE5}

\usepackage[skins]{tcolorbox}
\usepackage{enumitem}
\usepackage{caption}
\usepackage{microtype}
\usepackage{hyperref}
\usepackage{url}

\hypersetup{colorlinks=true, linkcolor=ctCdt, citecolor=ctCap, urlcolor=ctCap}
\setlist[itemize]{leftmargin=1.2em, itemsep=1pt, topsep=2pt, parsep=0pt}
\let\ctOldTop\toprule \let\ctOldMid\midrule \let\ctOldBottom\bottomrule
\renewcommand{\toprule}{\arrayrulecolor{ctCdt}\ctOldTop\arrayrulecolor{ctInkTwo}}
\renewcommand{\midrule}{\arrayrulecolor{ctRule}\ctOldMid\arrayrulecolor{ctInkTwo}}
\renewcommand{\bottomrule}{\arrayrulecolor{ctCdt}\ctOldBottom\arrayrulecolor{ctInkTwo}}

\newtcolorbox{takeaway}{enhanced, frame hidden, sharp corners, colback=ctSand,
  borderline west={2.6pt}{0pt}{ctCdt}, left=9pt, right=8pt, top=3.5pt, bottom=3.5pt,
  fontupper=\small, before skip=7pt, after skip=7pt}
\newtcolorbox{recipe}[1]{enhanced, colback=white, colframe=ctCdt, boxrule=0.7pt, arc=3pt,
  colbacktitle=ctCdt, coltitle=white, fonttitle=\small\bfseries, title={#1},
  left=7pt, right=7pt, top=4pt, bottom=4pt, fontupper=\small, before skip=6pt, after skip=8pt}
\DeclareRobustCommand{\badge}[1]{\tikz[baseline=(c.base)]\node[circle, fill=ctInk, text=white, inner sep=0.8pt,
  minimum size=9pt, font=\scriptsize\bfseries\sffamily](c){#1};}
\newcommand{\take}[1]{\textbf{\color{ctCdt}#1}\enspace}
\newcommand{\CDT}{\textsc{cdt}}

\title{The Canvas Reads the Tail: Diagnosing and Fixing Stopping in Masked-Diffusion VLMs for Table-to-LaTeX}
\author{Qingtao Xia,\quad Siyao Cheng,\quad Jiahua Bao,\quad Jie Liu \\
Harbin Institute of Technology, Harbin, China
}

\begin{document}
\maketitle
\lhead{Preprint}

\begin{abstract}
Masked-diffusion vision-language models generate responses within a preallocated canvas of mask tokens, making
termination sensitive to the available generation space. We investigate this sensitivity in table-to-LaTeX generation
with LLaDA-V and identify the padding-tail distribution used during supervised fine-tuning as a major factor. A
strong canvas-dependent bias in predicted termination is already present before the first denoising step. Across 300
validation tables, the descriptive canvas readout slope decreases from 0.86 for LLaDA-V without task-specific
fine-tuning to 0.31 with short-tail fine-tuning and 0.04 with long-tail fine-tuning. We introduce Canvas-Decoupled
Tail (\CDT), a simple data-preparation recipe that randomizes the padding extent without modifying the model
architecture or decoding algorithm. Across three training seeds, \CDT{} improves TEDS-Struct by an average of 33.4
points over a short-tail baseline (38.4, 31.0 and 30.9 per seed), approaching the performance of the original model
given the oracle answer length. An oracle-length intervention recovers 31.6 of the 35.7 points associated with
long-tail training. A capped long-tail variant also improves TEDS-Struct by 39.6 points on 1,000 tables from two
additional data sources. Despite improved termination, multi-row header flattening (22\% to 92\% across long-tail
seeds) and substantial seed variance persist, separating length-related generation failures from structural recognition
errors.
\end{abstract}

\begin{figure}[b]
  \centering
  \includegraphics[width=\textwidth]{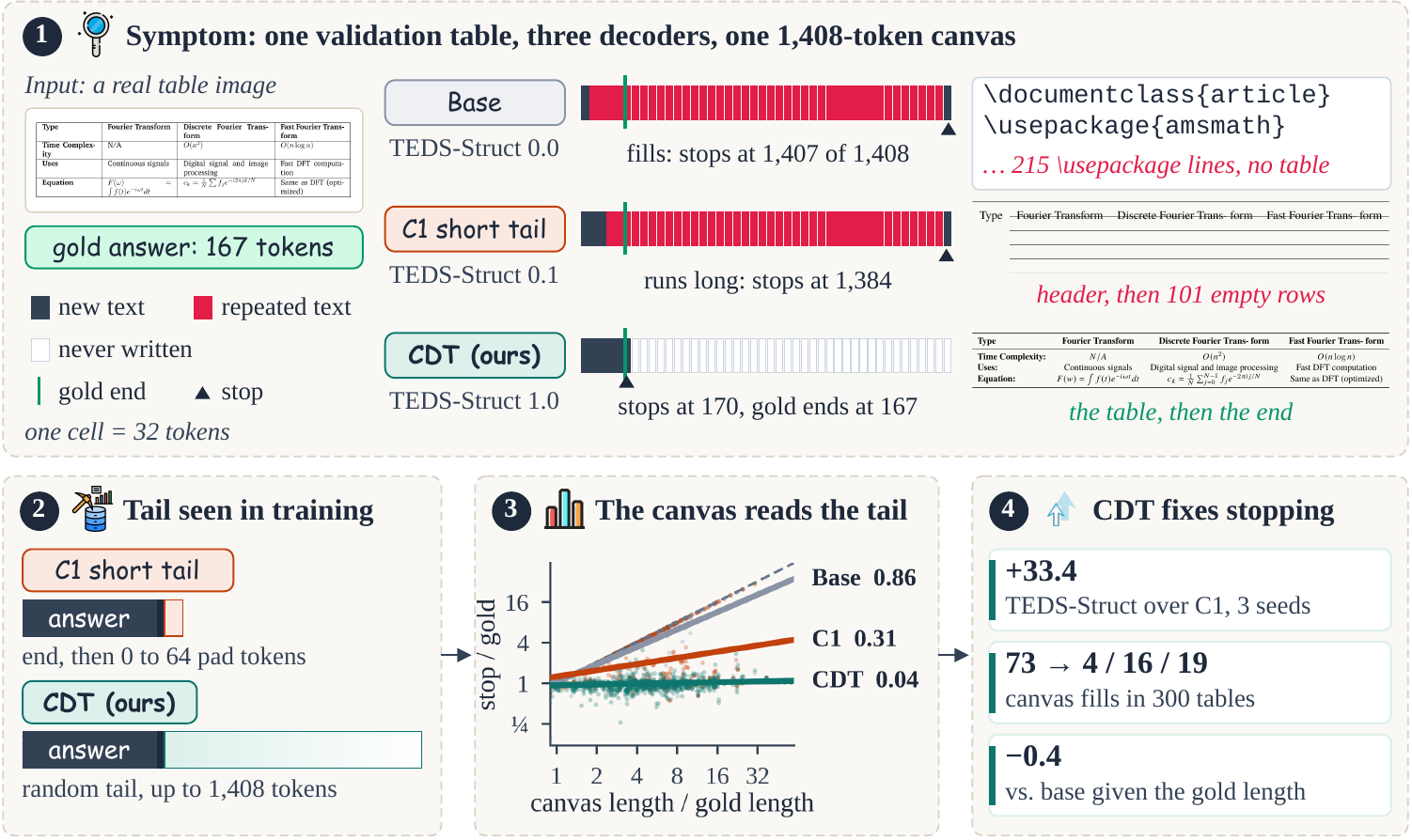}
  \caption{\textbf{The canvas reads the tail.} \badge{1}~One validation table on the 1,408-token canvas, 32 tokens per
  cell. The base repeats \texttt{\textbackslash usepackage} to the canvas end, C1 writes the header and then 101 empty
  rows, and \CDT{} stops three tokens after the gold end. Outputs are the models' own LaTeX, compiled. \badge{2}~C1 ends
  every training sequence within 64 tokens of the end token. \CDT{} lets the tail run to the canvas end. \badge{3}~Over
  300 tables the readout slope falls from 0.86 to 0.31 to 0.04. \badge{4}~\CDT{} over three seeds. A fixed rule picks
  the example (Appendix~\ref{app:cases}).}
  \label{fig:hero}
\end{figure}

\section{Introduction}\label{sec:intro}

Masked-diffusion language models generate by unmasking a fixed run of mask tokens
\citep{austin2021d3pm,sahoo2024mdlm,shi2024md4,nie2025llada}. Vision-language versions such as LLaDA-V
\citep{you2025lladav} decode the run block by block and stop at the first end token they commit. We call the run the
\emph{canvas}. A table-to-LaTeX canvas must hold the longest table, so most answers are much shorter than their canvas.

Figure~\ref{fig:hero} shows what happens on one validation table. LLaDA-V without task-specific fine-tuning writes a
LaTeX preamble until the canvas runs out. After fine-tuning with the usual short pad tail it writes the header, then
empty rows until token 1,384. With \CDT, our long random tail, it writes the table and stops at token 170. The gold
answer has 167 tokens.

\take{One quantity, three behaviors.} Across 300 validation tables the descriptive log-log readout slope of stop
position against canvas slack is 0.86 for the base model (0.78 on fixed 1,408-token decodes), 0.31 after short-tail
fine-tuning and 0.04 after long-tail fine-tuning. The slope tracks one property of the training data: how much room
the end token leaves before the end of the sequence.

\begin{itemize}
  \item \textbf{Diagnosis} (\S\ref{sec:diagnosis}). A descriptive canvas readout slope, a step-0 probe of predicted end
  position and a stop hazard, separating termination failures from structural recognition.
  \item \textbf{Fix} (\S\ref{sec:method}, \S\ref{sec:results}). \CDT{} draws the tail length at random up to the full
  canvas while keeping model, decoder and canvas unchanged. Across three seeds it improves TEDS-Struct by an average of
  33.4 points over the short tail (38.4, 31.0 and 30.9 per seed) and lands within seed variance of other long-tail
  recipes and of the base model given the gold length.
  \item \textbf{Transfer} (\S\ref{sec:e3}). A capped long-tail model gains 39.6 points on 1,000 tables from
  Table2LaTeX-RL and OmniDocBench, two sources absent from task-specific fine-tuning.
  \item \textbf{Limits} (\S\ref{sec:limits}). Gold length alone does not resolve header flattening, seeds of one recipe
  differ by up to 7.5 points, and a predicted structure plan does not help.
\end{itemize}

\section{Setup}\label{sec:setup}

\begin{table}[t]
  \centering
  \caption{\textbf{Four pad tails, one training recipe.} Each training answer is the LaTeX, one end token and $n$ pad
  tokens, with room $r = 1{,}408 - \ell - 1$ for an answer of $\ell$ tokens. Everything else is shared: 4,500
  image-LaTeX pairs, LoRA rank 64, 500 steps at batch 8 on one GPU. Mean $n$ is simulated on the training set.}
  \label{tab:recipes}
  \small
  \begin{tabular}{@{}llcr@{}}
\toprule
Recipe & Pad tokens $n$ after the end token & Loss on the pads & Mean $n$ \\
\midrule
C1 short tail & $n \sim \mathcal{U}\{0,\dots,64\}$ & weight 1 each & 32 \\
Batch-8 padding & pad to the longest of 8 answers & weight 1 each & 581$^\ast$ \\
Capped long tail & as CDT & 32 in total & 761 \\
\rowcolor{ctCdtTint}
\textbf{CDT (ours)} & $n=r$ w.p.\ $\tfrac12$, else $n \sim \mathcal{U}\{0,\dots,r\}$ & weight 1 each & 761 \\
\bottomrule
\end{tabular}
\\[2pt]
  \parbox{0.95\linewidth}{\footnotesize\centering$^\ast$median 523, and 12.6\% of answers get no pad at all.
}
\end{table}

\take{Model.} LLaDA-V \citep{you2025lladav}, built on LLaDA-8B \citep{nie2025llada}, fine-tuned with LoRA
\citep{hu2022lora} on 3,000 arXiv tables and 1,500 synthetic tables. Only the pad tail differs between recipes
(Table~\ref{tab:recipes}). At one answer per GPU, LLaDA's own rule of padding to the longest answer in the batch adds
no tail at all, so we simulate a batch of 8 for that recipe.

\take{Decoding.} Semi-autoregressive blocks of 32 tokens \citep{arriola2025bd3lm}, one token per step in confidence
order, temperature 0 and a prefix cache \citep{wu2025fastdllm}, on a 1,408-token canvas. Decoding stops at the first
committed end token once all earlier positions are filled. A post-processor that never sees the gold keeps the first
complete table. A decode \emph{fills} the canvas when it stops at its last position.

\take{Evaluation.} 300 validation tables from 181 arXiv papers that share no paper with the 3,000 arXiv training
tables (the full 4,500-example training split also includes 1,500 synthetic tables, and 3,800 denotes the combined
pre-filter arXiv pool). Because these 300 validation tables guided development, \S\ref{sec:e3} adds 1,000 tables from
two sources absent from task-specific fine-tuning. The metric is TEDS-Struct \citep{zhong2020pubtabnet}, scaled to 100
(Figure~\ref{fig:hero} reports the equivalent 0 to 1 scale on its panel labels). Intervals are 95\% hierarchical
bootstraps over papers and training runs (10,000 draws). Seeds of one recipe differ by up to 7.5 points, so every
long-tail recipe has three seeds, C1 has one training run, and every comparison uses decodes from one GPU type.

\section{The canvas reads the tail}\label{sec:diagnosis}

\begin{figure}[t]
  \centering
  \includegraphics[width=\textwidth]{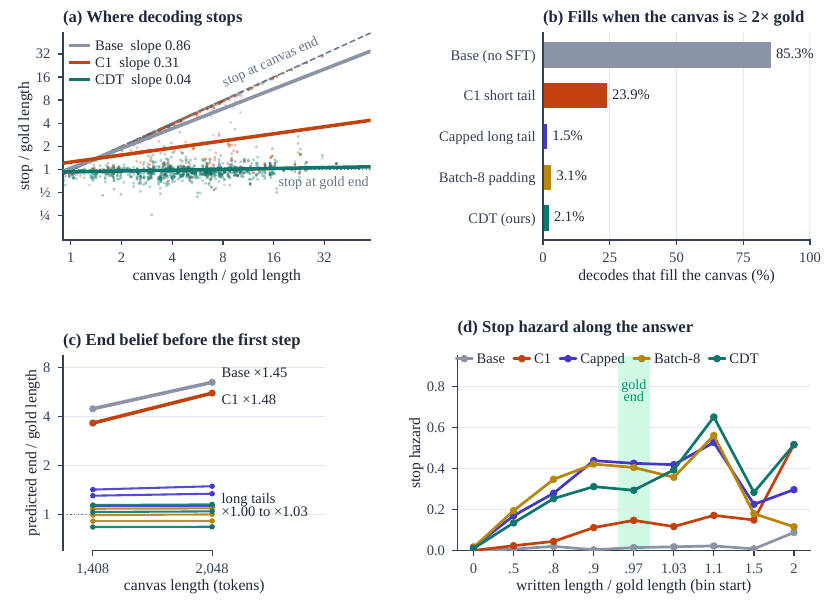}
  \caption{\textbf{Diagnosis.} (a)~Stop position $s$ against canvas length $L$, both divided by the gold length $g$, with
  least-squares lines on log scales (base 600 decodes, C1 600, \CDT{} 900). (b)~Share of decodes that fill the canvas
  when it is at least twice the gold length. (c)~Median end position predicted at step 0, before any token is written,
  for canvases of 1,408 and 2,048 tokens. Each long-tail line is one seed. (d)~Probability of stopping in each bin of
  written length, among decodes still running.}
  \label{fig:readout}
\end{figure}

\take{Descriptive readout slope.} We regress $\log(s/g)$ on $\log(L/g)$, where $s$ is the stop position, $g$ is the
gold length and $L$ is the canvas length (Figure~\ref{fig:readout}a). Because both axes share denominator $g$ and most
decodes use fixed $L = 1{,}408$, this slope is a descriptive measure of whether stops track the table ($0$) or the
canvas ($1$) and does not by itself establish causal elasticity under varying $L$. Across all decodes per family
(Appendix~\ref{app:readout}), the slope falls from 0.86 for the base model (0.78 on fixed 1,408-token decodes, B0) to
0.31 for C1 (0.31 on PRO 6000, B1p) and to 0.05, 0.04 and 0.04 for the capped, batch-8 and \CDT{} tails (single-run
fixed-1,408 ranges $-0.06$ to $0.11$). On a paired canvas check for the same capped checkpoint on PRO 6000, expanding
$L$ from 1,408 to 2,048 keeps TEDS-Struct at 87.5 and 87.3 with 3 and 5 fills. When the canvas is at least twice the
gold length, 85.3\% of base decodes and 23.9\% of C1 decodes fill it, against 1.5\% to 3.1\% for long tails
(Figure~\ref{fig:readout}b).

\take{Step-0 termination bias.} A strong canvas-dependent bias in predicted termination is already present before the
first denoising step. At step 0 (all-masked canvas $x = \texttt{[MASK]}^L$, full prompt attention without prefix cache,
formal definition in Appendix~\ref{app:repro}), we compute per-position end mass
$m(q) = p_\theta(\texttt{<|eot\_id|>} \mid x, q) + p_\theta(\texttt{<|endoftext|>} \mid x, q)$ and define the
predicted median end as $q_{50} = \min\{q : m(q) \ge 0.5\}$ (or $L$ if unreached). Its median over 300 tables sits at
4.47 gold lengths for the base model and 3.65 for C1. Growing the canvas from 1,408 to 2,048 moves per-table
$q_{50}(2048)/q_{50}(1408)$ by a median ratio of 1.45\texttimes{} for the base and 1.48\texttimes{} for C1, while long
tails move by 1.00\texttimes{} to 1.03\texttimes{} (Figure~\ref{fig:readout}c). Given the full gold prefix, C1 puts
0.99 of its end mass on the gold end. C1 recognizes the end of a table, yet its step-0 belief tracks the canvas.

\take{Where stops happen.} Treating canvas exhaustion ($s = L$) as right censoring, C1 rarely terminates near the gold
end: its hazard there is 0.15, against 0.29 to 0.42 for the long tails (Figure~\ref{fig:readout}d). The base model
almost never terminates before the canvas ends.

\begin{takeaway}
\textbf{Takeaway.} A strong canvas-dependent termination bias is already present before the first denoising step, shaped
by how far the training tail placed the end token from the sequence boundary. A short tail reinforces that boundary cue,
while a long random tail substantially weakens it.
\end{takeaway}

\section{CDT: a canvas-decoupled tail}\label{sec:method}

\begin{figure}[t]
  \centering
  \includegraphics[width=\textwidth]{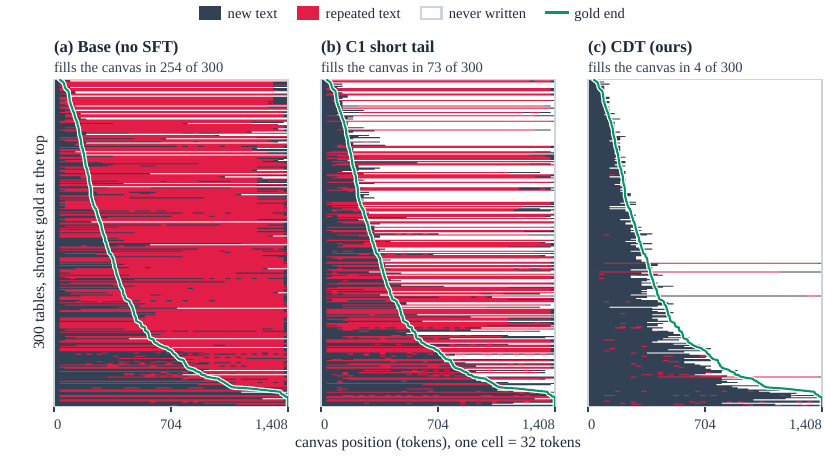}
  \caption{\textbf{Every decode on the canvas.} All 300 validation tables, one row each and sorted by gold length,
  decoded by the three models of Figure~\ref{fig:hero}. Each cell is 32 tokens of the 1,408-token canvas: new text,
  text that repeats an earlier 16-token span, or never written. The emerald curve is the gold end, clipped at the canvas
  end for the 9 golds that are longer. Base decodes ran on A800, the other two on PRO 6000.}
  \label{fig:canvas}
\end{figure}

\take{Why it works.} Under C1 the end always sits within 64 tokens of the sequence end, so the sequence length is
nearly a length oracle and the model learns to read it. Under \CDT{} the gap between the end token and the canvas end is
spread over the available room, so \CDT{} substantially weakens the dependence between the answer boundary and the
training sequence boundary. Half of the samples span the canvas exactly, so training also sees the inference length.

\begin{recipe}{CDT in one line of data preparation}
For a training answer of $\ell$ tokens, let $r = L - \ell - 1$ with the inference canvas $L = 1{,}408$. Append one end
token and $n$ pad tokens, with
\[
  n = r \ \text{ with probability } \tfrac12, \qquad n \sim \mathcal{U}\{0,\dots,r\} \ \text{ otherwise}.
\]
Every pad is an ordinary masked-diffusion target with weight 1, and the loss is normalized by the full response
length. Nothing else changes: data, masking schedule, LoRA, steps, decoder and canvas.
\end{recipe}

\take{Other long tails.} Table~\ref{tab:recipes} lists the two other long tails we compare. The capped tail caps the
pads' total loss weight at 32, and batch-8 padding pads to the longest of 8 answers.

\take{On every table.} Figure~\ref{fig:canvas} lays out all 300 validation decodes of the three models of
Figure~\ref{fig:hero}. The base writes to the end of the canvas in 254 of them, mostly repeating itself. The short-tail
model often runs far past the gold end and fills the canvas 73 times. \CDT{} follows the gold end and fills it 4 times.

\section{Results}\label{sec:results}

\take{A long tail fixes stopping.} \CDT{} scores 87.8, 80.4 and 80.3 on three seeds, 82.8 on average, against 49.4 for
the short tail (Table~\ref{tab:main}). The weakest seed still leads by 30.9 points. Canvas fills drop from 73 to 4, 16
and 19.

\take{Which long tail matters little.} The capped tail (83.7), batch-8 padding (84.3) and \CDT{} (82.8) cannot be told
apart, and all three sit at the level of the untrained base given the gold length (83.2). We keep \CDT{} as the
simplest member of the class. It has no loss cap to tune and no dependence on batch size.

\begin{table}[t]
  \centering
  \caption{\textbf{Main result on 300 validation tables} (PRO 6000 decodes, TEDS-Struct). Across three seeds, \CDT{}
  improves over the single C1 short-tail run by an average of 33.4 points (38.4, 31.0 and 30.9 per seed). Against the
  other long tails and the base model given the gold length, every mean difference is under 1.5 points and every
  interval contains zero. Canvas fills count decodes that stop at the canvas end.}
  \label{tab:main}
  \small
  \setlength{\tabcolsep}{4pt}
  \begin{tabular}{@{}lccccc@{}}
\toprule
Tail recipe & Runs & TEDS-Struct per run & Mean & Canvas fills & CDT minus recipe [95\% CI] \\
\midrule
C1 short tail & 1 & 49.4 & 49.4 & 73 & $+33.4$ [$+27.5$, $+39.7$] \\
Base given the gold length & 0 & 83.2 & 83.2 & n/a & $-0.4$ [$-4.9$, $+4.5$] \\
Capped long tail & 3 & 83.9 / 82.0 / 85.1 & 83.7 & 15 / 14 / 12 & $-0.8$ [$-5.4$, $+3.8$] \\
Batch-8 padding & 3 & 86.5 / 86.2 / 80.0 & 84.3 & 4 / 8 / 30 & $-1.4$ [$-6.7$, $+4.5$] \\
\midrule
\rowcolor{ctCdtTint}
\textbf{CDT (ours)} & 3 & 87.8 / 80.4 / 80.3 & \textbf{82.8} & 4 / 16 / 19 & reference \\
\bottomrule
\end{tabular}

\end{table}

\begin{figure}[t]
  \centering
  \includegraphics[width=\textwidth]{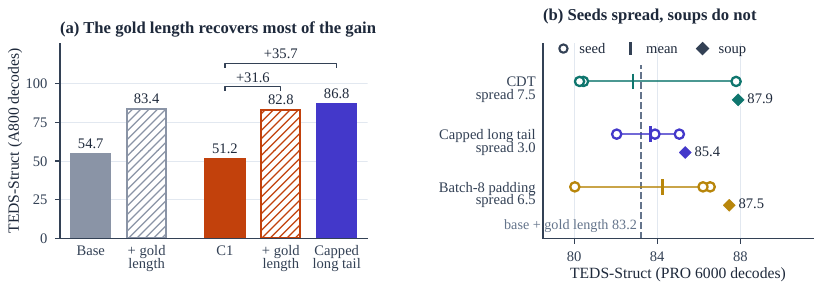}
  \caption{\textbf{Where the gain comes from.} (a)~A800 decodes. Giving the short-tail model the gold length recovers
  31.6 of the 35.7 points that the capped long tail gains. Hatched bars use the gold length. (b)~PRO 6000 decodes. Seeds
  of one recipe spread by up to 7.5 points. A uniform weight soup of the three seeds lands at or above the best seed of
  its recipe.}
  \label{fig:results}
\end{figure}

\take{Length explains the gain.} On A800 decodes the capped tail beats C1 by 35.7 points [30.7, 40.6]. Decoding C1 on a
canvas cut to the gold length recovers 31.6 of them [27.0, 36.4] (Figure~\ref{fig:results}a). The base given the gold
length scores 83.4 on the same GPU.

\take{Seeds matter as much as recipes.} The three \CDT{} seeds span 7.5 points and fill the canvas 4 to 19 times
(Figure~\ref{fig:results}b). Averaging the merged full weights (effective $\Delta W = B A$, Appendix~\ref{app:soups})
of the three seeds \citep{wortsman2022soups} gives 87.9 for \CDT, 85.4 for the capped tail and 87.5 for batch-8. In our
observed three-seed runs, each soup lands at or above the best single seed of its recipe (difference 0.4 [$-2.2$, 2.9]
across recipes), offering practical variance control at the cost of three trainings.

\take{Training cost and stopping efficiency.} Long tails raise training sequence length (Table~\ref{tab:recipes}, mean
761 pad tokens for \CDT{} against 32 for C1) while cutting canvas exhaustion sharply at inference (fill rate 4.3\% for
\CDT, 4.6\% for capped and 4.7\% for batch-8, against 24.3\% for C1 across 300 tables). Because our block-32 decoder
stops once an end token commits and all earlier positions are filled, avoiding canvas exhaustion reduces wasted
denoising blocks. Full NFE and wall-clock profiling across recipes is left to the next revision.

\subsection{Off distribution}\label{sec:e3}

\take{Setup.} We decode the first 500 test tables, by ID, of Table2LaTeX-RL \citep{ling2025table2latexrl} and of
OmniDocBench \citep{ouyang2025omnidocbench} with the short tail and the capped long tail, one training run each. No
development decision used these outputs.

\begin{figure}[t]
  \centering
  \begin{minipage}[c]{0.385\textwidth}
    \centering
    \includegraphics[width=\linewidth]{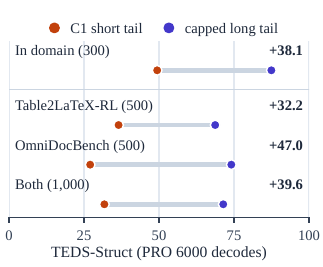}
  \end{minipage}\hfill
  \begin{minipage}[c]{0.595\textwidth}
    \centering
    \footnotesize
    \setlength{\tabcolsep}{3.5pt}
    \begin{tabular}{@{}lccc@{}}
\toprule
Gold answer & C1 & Capped & Difference [95\% CI] \\
\midrule
\multicolumn{4}{@{}l}{\textit{Table2LaTeX-RL}} \\
fits the canvas (188) & 36.0 & 79.4 & $+43.4$ [$+37.1$, $+49.6$] \\
too long (312) & 36.8 & 62.3 & $+25.5$ [$+21.2$, $+29.7$] \\
\addlinespace
\multicolumn{4}{@{}l}{\textit{OmniDocBench}} \\
fits the canvas (472) & 26.2 & 74.9 & $+48.7$ [$+44.5$, $+53.1$] \\
too long (28) & 41.3 & 60.1 & $+18.9$ [$+7.2$, $+31.4$] \\
\midrule
Both sources (1,000) & 31.8 & 71.4 & $+39.6$ [$+37.2$, $+42.1$]$^\ast$ \\
\bottomrule
\end{tabular}

  \end{minipage}
  \caption{\textbf{Off distribution: the long tail transfers.} TEDS-Struct of the short tail (C1) and the capped long
  tail on 1,000 tables from two sources absent from training. Left: totals, with the in-distribution gap for reference.
  Right: gold answers that fit the 1,408-token canvas or are too long for it. Intervals resample source documents,
  and the total's interval ($\ast$) resamples tables.}
  \label{fig:e3}
\end{figure}

\take{The fix transfers.} The long tail gains 39.6 points [37.2, 42.1] overall, 32.2 on Table2LaTeX-RL and 47.0 on
OmniDocBench (Figure~\ref{fig:e3}). The short tail falls from 49.4 in distribution to 31.8. 312 Table2LaTeX-RL
answers are longer than the canvas, and even there the long tail gains 25.5 points.

\begin{figure}[t]
  \centering
  \includegraphics[width=\textwidth]{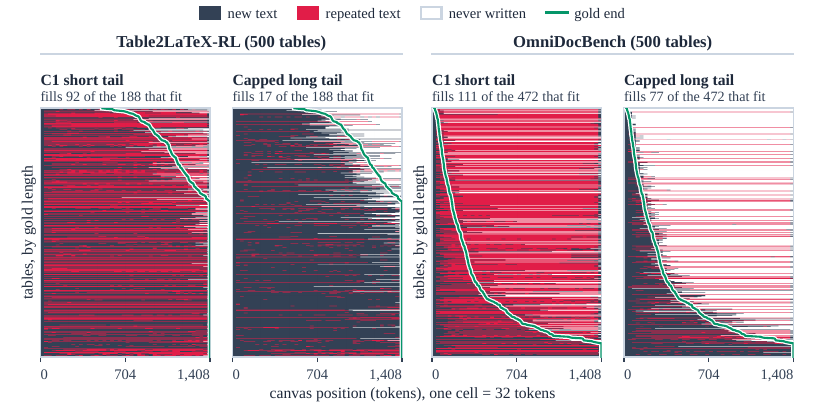}
  \caption{\textbf{Every off-distribution decode.} The 1,000 tables of Figure~\ref{fig:e3}, sorted by gold length within
  each source and drawn as in Figure~\ref{fig:canvas}. Where the gold end meets the right edge, the gold is longer than
  the canvas (312 Table2LaTeX-RL and 28 OmniDocBench tables). Fill counts cover the tables whose gold fits.}
  \label{fig:canvas_e3}
\end{figure}

\take{Where the short tail fails.} Figure~\ref{fig:canvas_e3} shows every decode. Where the gold fits the canvas, C1
fills it in 92 of 188 Table2LaTeX-RL tables and in 111 of 472 OmniDocBench tables, against 17 and 77 for the capped
tail. Figure~\ref{fig:cases}a shows one of these decodes: C1 nests \texttt{\textbackslash multicolumn} calls until the
canvas ends.

\section{What length cannot fix}\label{sec:limits}

\begin{figure}[t]
  \centering
  \includegraphics[width=\textwidth]{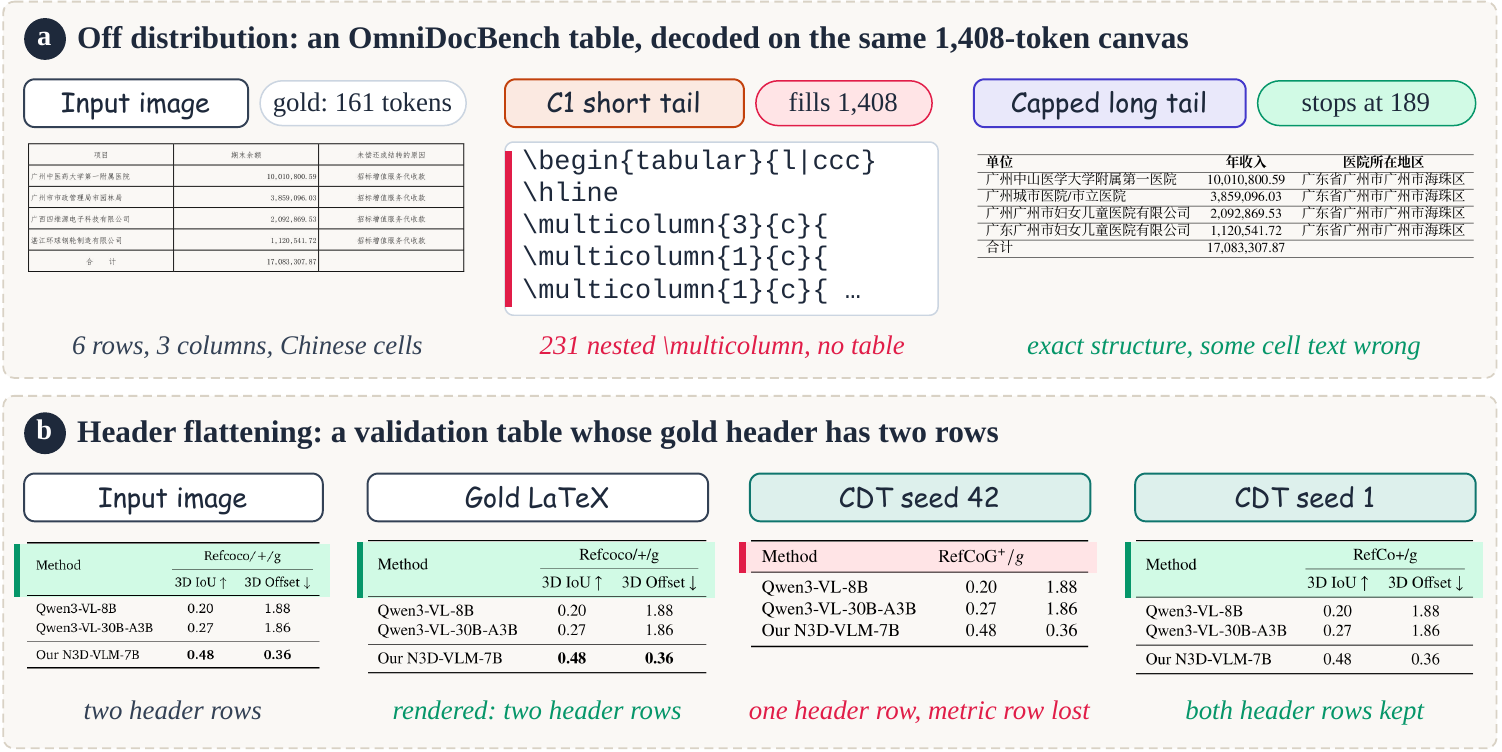}
  \caption{\textbf{Two real cases, rendered from each model's own LaTeX.} (a)~An OmniDocBench table outside the training
  distribution. C1 opens 231 nested \texttt{\textbackslash multicolumn} calls and fills the canvas. The capped long
  tail writes all six rows with the exact structure and stops at token 189, with some cell text wrong. (b)~A validation
  table whose gold header has two rows (emerald). \CDT{} seed 42 writes one header row and drops the metric row (rose).
  \CDT{} seed 1 keeps both. Both cases follow fixed selection rules (Appendix~\ref{app:cases}).}
  \label{fig:cases}
\end{figure}

\begin{figure}[t]
  \centering
  \includegraphics[width=\textwidth]{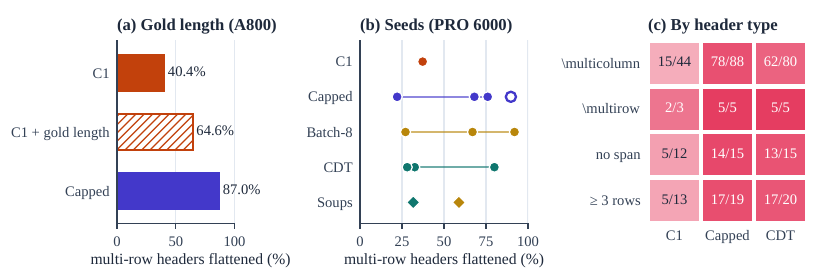}
  \caption{\textbf{Header flattening.} Share of tables whose gold header has two or more rows that a model writes with
  one. The header is every row above the first heavy rule. (a)~A800: giving C1 the gold length raises flattening.
  (b)~PRO 6000: one dot per training run. Long-tail seeds range from 22\% to 92\%. The hollow dot is a capped run
  trained on another GPU type. (c)~Flattened over multi-row gold headers, by the spanning cell the gold header uses.}
  \label{fig:flatten}
\end{figure}

\take{Header flattening.} A model that stops well can still lose a header row (Figure~\ref{fig:cases}b). Among gold
tables with a multi-row header, C1 flattens 40.4\% on A800, C1 given the gold length 64.6\% and the capped tail
87.0\% (Figure~\ref{fig:flatten}a). Because parse rates differ across models, we also control on the common subset of
53 tables that all three A800 runs parse: flattening counts are 21 (39.6\%), 37 (69.8\%) and 48 (90.6\%), and on the 53
tables that PRO 6000 C1, capped and \CDT{} seed 42 all parse, counts are 22, 47 and 46 (full parse-failure, flattened
and preserved counts in Appendix~\ref{app:flatten}). Gold length alone does not resolve header flattening. It also
swings with the seed: \CDT{} seeds 1 and 2 flatten 32.6\% and 28.1\% (Figure~\ref{fig:flatten}b), and every header type
is affected (Figure~\ref{fig:flatten}c).

\take{Structure as a plan.} Writing a structure skeleton with \CDT{} and then filling it scores 80.4, the same as the
skeleton alone. That is 7.0 points [$-9.7$, $-4.3$] below the capped tail and $-2.4$ [$-7.3$, 2.3] against the \CDT{}
seeds. A predicted plan carries no gain into the final table.

\take{Seeds.} Two runs of one recipe can differ by 7.5 points. Single-run differences below that size are not reliable
findings in this setting, which is why our in-distribution long-tail comparisons use three seeds and hierarchical
intervals \citep{dodge2020finetuning}. Both C1 in distribution and the off-distribution capped comparison use one
training run per recipe, which we note as a scope boundary.

\section{Related work}\label{sec:related}

\take{Masked-diffusion language and vision-language models.} Discrete and masked diffusion
\citep{austin2021d3pm,lou2024sedd,sahoo2024mdlm,shi2024md4} scaled to LLaDA \citep{nie2025llada} and Dream
\citep{ye2025dream}, and to vision-language models such as LLaDA-V \citep{you2025lladav}, LaViDa \citep{li2025lavida}
and MMaDA \citep{yang2025mmada}. Block decoding and caching \citep{arriola2025bd3lm,wu2025fastdllm} make long canvases
practical. These models inherit a fixed canvas, which this paper studies.

\take{Length and padding in diffusion language models.} Inference-side methods adjust the canvas dynamically: DAEDAL
grows the canvas from end-token confidence \citep{li2025daedal}, FlexMDM learns insertions \citep{kim2025flexmdm},
DreamOn expands or contracts masked spans for code infilling \citep{wu2026dreamon}, LR-DLLM regularizes length at
inference \citep{cheng2026lrdllm}, CAL reads an implicit length signal from first-step confidence \citep{liu2026cal}
and $\rho$-EOS monitors implicit EOS density during denoising \citep{rhoeos2026}. On the training side, Rainbow Padding
\citep{kim2025rainbow} cycles distinct pad tokens to prevent early termination, VoidPadding \citep{voidpadding2026}
decouples EOS and padding semantics to prevent EOS overflow, Dream-Coder 7B \citep{dreamcoder2025} studies SFT padding
pathology with random truncation, and PACS \citep{pacs2026} shows that longer canvases induce longer answers and
compares batch-max, dataset-max and random visible training lengths. Our contribution isolates the effect of SFT tail
extent on termination in fixed-canvas visual structured generation, quantifies canvas-dependent termination bias at
step 0 before decoding, and uses oracle-length interventions to separate length failures from structural recognition
errors.

\take{Table-to-LaTeX.} Image-to-markup generation \citep{deng2017im2markup} and table recognition with TEDS
\citep{zhong2020pubtabnet} grew into LaTeX benchmarks such as Table2LaTeX-RL \citep{ling2025table2latexrl} and
document parsing suites such as OmniDocBench \citep{ouyang2025omnidocbench}. Autoregressive models stop by emitting an
end token. A masked-diffusion model must also size its answer, which makes stopping a first-order problem here.

\section{Limitations and conclusion}\label{sec:conclusion}

\begin{table}[t]
  \centering
  \caption{\textbf{What the evidence supports.} Each claim with its decisive number and its scope.}
  \label{tab:claims}
  \small
  \setlength{\tabcolsep}{4pt}
  \begin{tabular}{@{}>{\raggedright\arraybackslash}p{0.31\linewidth}>{\raggedright\arraybackslash}p{0.42\linewidth}>{\raggedright\arraybackslash}p{0.23\linewidth}@{}}
    \toprule
    Claim & Evidence & Scope \\
    \midrule
    The training tail shapes stopping & descriptive slope 0.86 / 0.31 / 0.04 & 300 tables (0.78 / 0.31 on fixed 1,408) \\
    A long random tail fixes stopping & $+33.4$ [$+27.5$, $+39.7$] mean over C1 & 3 \CDT{} seeds vs.\ 1 C1 run \\
    Long tails perform within seed variance & within 1.5 points of each other and gold-length base & intervals include 0 \\
    The fix transfers off distribution & $+39.6$ [$+37.2$, $+42.1$] on 1,000 new tables & capped tail, 1 run each \\
    Gold length alone leaves headers flat & flattening 40.4\% $\to$ 64.6\% (21 $\to$ 37 on 53 common) & A800 decodes \\
    \rowcolor{ctErrTint}
    Predicted plans do not help & $-2.4$ [$-7.3$, $+2.3$] against the \CDT{} seeds & skeleton, then infill \\
    \bottomrule
  \end{tabular}
\end{table}

\take{Limitations.} One model family and one task. The off-distribution test uses the capped tail with one training
run per recipe, and C1 uses one training run in distribution. Training steps are matched across recipes (500 steps),
whereas total training tokens and relative content-token weights differ between short and long tails and are not fully
decoupled. A fixed full-tail control (always padding to 1,408) and a paired multi-canvas decode sweep across
$L \in \{1{,}024, 1{,}408, 2{,}048, 2{,}816\}$ remain for the next revision. The validation tables also guided
development, and exact-structure rates do not improve reliably.

\take{Conclusion.} In a fixed-canvas masked-diffusion VLM, a strong canvas-dependent termination bias is already present
before the first denoising step, shaped by the pad tail of supervised fine-tuning. Drawing the tail at random up to the
full canvas (\CDT) substantially weakens this boundary cue and brings structure scores to the level of the base model
given the oracle length. A capped long tail retains a 39.6-point lead on 1,000 tables from two additional sources.
Header flattening and seed variance persist, separating length-related stopping failures from structural recognition
errors.

\bibliographystyle{plainnat}
\bibliography{refs}

\clearpage
\appendix
\section{All decodes}\label{app:conditions}

\begin{table}[H]
  \centering
  \caption{Every decode in the paper. Canvas: the fixed 1,408 tokens, a hinted length, the gold length (fills do not
  apply), or 2,048. Two-stage decodes write a structure skeleton and then fill it. A800 and PRO 6000 decodes are
  compared only within a GPU type.}
  \label{tab:conditions}
  \small
  \setlength{\tabcolsep}{4pt}
  \begin{tabular}{@{}llllrrr@{}}
\toprule
ID & Tail & Weights & Decode host & Window & TEDS-Struct & Fills \\
\midrule
B0 & base & LLaDA-V, no SFT & A800 & 1,408 & 54.7 & 254 \\
B6 & base & LLaDA-V, no SFT & A800 & hinted & 74.4 & 296 \\
B7 & base & LLaDA-V, no SFT & A800 & gold & 83.4 & n/a \\
B1 & C1 & \texttt{pg\_sft\_single} & A800 & 1,408 & 51.2 & 73 \\
B8 & C1 & \texttt{pg\_sft\_single} & A800 & gold & 82.8 & n/a \\
B2 & capped & \texttt{pg\_sft\_len} (H800) & A800 & 1,408 & 86.8 & 7 \\
B3 & capped & \texttt{pg\_sft\_len} (H800) & A800 & hinted & 84.9 & 78 \\
B4 & two-stage & anchored skeleton, then infill & A800 & 1,408 & 86.7 & 0 \\
B5 & two-stage & plain skeleton, then infill & A800 & 1,408 & 79.7 & 0 \\
B1p & C1 & \texttt{pg\_sft\_single} & PRO 6000 & 1,408 & 49.4 & 73 \\
B7p & base & LLaDA-V, no SFT & PRO 6000 & gold & 83.2 & n/a \\
B2p & capped & \texttt{pg\_sft\_len} (H800) & PRO 6000 & 1,408 & 87.5 & 3 \\
B2p2048 & capped & \texttt{pg\_sft\_len} (H800) & PRO 6000 & 2,048 & 87.3 & 5 \\
B12 & capped & seed 42 & PRO 6000 & 1,408 & 83.9 & 15 \\
CAP\_s1 & capped & seed 1 & PRO 6000 & 1,408 & 82.0 & 14 \\
CAP\_s2 & capped & seed 2 & PRO 6000 & 1,408 & 85.1 & 12 \\
B11 & CDT & seed 42 & PRO 6000 & 1,408 & 87.8 & 4 \\
CDT\_s1 & CDT & seed 1 & PRO 6000 & 1,408 & 80.4 & 16 \\
CDT\_s2 & CDT & seed 2 & PRO 6000 & 1,408 & 80.3 & 19 \\
LLB8 & batch-8 & seed 42 & PRO 6000 & 1,408 & 86.5 & 4 \\
LLB8\_s1 & batch-8 & seed 1 & PRO 6000 & 1,408 & 86.2 & 8 \\
LLB8\_s2 & batch-8 & seed 2 & PRO 6000 & 1,408 & 80.0 & 30 \\
SOUP\_CDT & CDT & soup of 3 seeds & PRO 6000 & 1,408 & 87.9 & 5 \\
SOUP\_CAP & capped & soup of 3 seeds & PRO 6000 & 1,408 & 85.4 & 9 \\
SOUP\_LLB8 & batch-8 & soup of 3 seeds & PRO 6000 & 1,408 & 87.5 & 6 \\
B14 & two-stage & CDT skeleton, then infill & PRO 6000 & skeleton & 80.4 & 0 \\
\bottomrule
\end{tabular}

\end{table}

\section{Readout, probe and hazard}\label{app:readout}

\begin{table}[H]
  \centering
  \caption{Canvas readout by recipe family. Slack is $L/g$. Fills count decodes that stop at the canvas end.}
  \label{tab:readout}
  \small
  \begin{tabular}{@{}lrrrrr@{}}
\toprule
Recipe & Decodes & Slope & Fill rate, slack $\geq 2$ & Median $s/g$, slack $\geq 2$ & Fills \\
\midrule
Base & 600 & 0.86 & 85.3\% & 4.13 & 550 \\
C1 short tail & 600 & 0.31 & 23.9\% & 1.94 & 146 \\
Capped long tail & 2100 & 0.05 & 1.5\% & 0.91 & 134 \\
CDT long tail & 900 & 0.04 & 2.1\% & 0.95 & 39 \\
Batch-8 padding & 900 & 0.04 & 3.1\% & 0.91 & 42 \\
\bottomrule
\end{tabular}

\end{table}

\begin{table}[H]
  \centering
  \caption{Step-0 end belief. Median predicted end $q_{50}$ over gold length at canvases of 1,408 and 2,048 tokens, the
  median of per-table ratios $q_{50}(2048)/q_{50}(1408)$, and the end mass at the gold end given the gold prefix.
  Ranges span three seeds.}
  \label{tab:probe}
  \small
  \begin{tabular}{@{}lcccc@{}}
\toprule
Recipe & End belief / gold, 1,408 & End belief / gold, 2,048 & Ratio & $P(\text{end at gold end})$ \\
\midrule
Base & 4.47 & 6.50 & 1.45 & 0.27 \\
C1 short tail & 3.65 & 5.58 & 1.48 & 0.99 \\
Capped long tail & 1.13 to 1.42 & 1.13 to 1.49 & 1.01 to 1.03 & 1.00 \\
CDT long tail & 0.84 to 1.14 & 0.84 to 1.15 & 1.00 to 1.01 & 1.00 \\
Batch-8 padding & 0.91 to 1.08 & 0.91 to 1.09 & 1.00 to 1.01 & 1.00 \\
\bottomrule
\end{tabular}

\end{table}

\begin{table}[H]
  \centering
  \caption{Stop hazard by bin of written length over gold length, with the decodes at risk in each bin.}
  \label{tab:hazard}
  \small
  \setlength{\tabcolsep}{4pt}
  \begin{tabular}{@{}lrrrrrrrrr@{}}
\toprule
Bin start ($s/g$) & 0 & 0.5 & 0.8 & 0.9 & 0.97 & 1.03 & 1.1 & 1.5 & 2 \\
\midrule
Base & 0.00 & 0.01 & 0.02 & 0.00 & 0.01 & 0.02 & 0.02 & 0.01 & 0.09 \\
C1 & 0.00 & 0.02 & 0.04 & 0.11 & 0.15 & 0.12 & 0.17 & 0.15 & 0.52 \\
Capped & 0.02 & 0.17 & 0.28 & 0.44 & 0.42 & 0.42 & 0.53 & 0.23 & 0.30 \\
CDT & 0.01 & 0.13 & 0.25 & 0.31 & 0.29 & 0.39 & 0.65 & 0.28 & 0.52 \\
Batch-8 & 0.01 & 0.19 & 0.35 & 0.42 & 0.40 & 0.36 & 0.56 & 0.18 & 0.12 \\
\midrule
Base at risk & 300 & 300 & 297 & 287 & 284 & 277 & 270 & 252 & 228 \\
C1 at risk & 300 & 300 & 293 & 278 & 245 & 206 & 181 & 148 & 122 \\
Capped at risk & 900 & 885 & 735 & 523 & 292 & 165 & 95 & 40 & 27 \\
CDT at risk & 900 & 891 & 771 & 572 & 392 & 270 & 163 & 53 & 33 \\
Batch-8 at risk & 900 & 887 & 715 & 463 & 267 & 157 & 100 & 39 & 26 \\
\bottomrule
\end{tabular}

\end{table}

\section{Seed soups}\label{app:soups}

A soup averages the merged full weights (effective $\Delta W = B A$, after \texttt{merge\_and\_unload}, in fp32 then
cast back to bf16) of the three seeds of one recipe with equal weights \citep{wortsman2022soups} and is decoded like
any other run. Averaging separate LoRA $A$ and $B$ factors is not equivalent because independent LoRA initializations
are nearly orthogonal.

\begin{table}[H]
  \centering
  \caption{Uniform weight soups of three seeds (PRO 6000, 300 tables, TEDS-Struct). Hierarchical 95\% intervals.}
  \label{tab:soups}
  \small
  \begin{tabular}{@{}lcc@{}}
\toprule
Comparison (PRO 6000, 300 tables) & Difference & 95\% CI \\
\midrule
Three soups minus the nine seeds & $+3.3$ & [$+0.6$, $+6.0$] \\
Three soups minus base with gold length & $+3.7$ & [$+0.8$, $+6.6$] \\
Three soups minus each recipe's best seed & $+0.4$ & [$-2.2$, $+2.9$] \\
Three soups minus capped tail trained on H800 & $-0.5$ & [$-3.1$, $+1.7$] \\
CDT soup minus CDT seed 42 & $+0.1$ & [$-2.1$, $+2.2$] \\
\bottomrule
\end{tabular}

\end{table}

\section{Off distribution in full}\label{app:e3}

Table~\ref{tab:e3full} adds the source totals and the number of documents behind each interval to
Figure~\ref{fig:e3}.

\begin{table}[H]
  \centering
  \caption{Off distribution by source and length stratum. Sources counts the documents that the intervals resample.
  The total's interval ($\ast$) resamples tables.}
  \label{tab:e3full}
  \small
  \setlength{\tabcolsep}{4pt}
  \begin{tabular}{@{}llrrrcc@{}}
\toprule
Subset & Gold length & Tables & Sources & C1 & Capped & Difference [95\% CI] \\
\midrule
Table2LaTeX-RL & all & 500 & 433 & 36.5 & 68.7 & $+32.2$ [$+28.6$, $+35.9$] \\
 & fits the canvas & 188 & 180 & 36.0 & 79.4 & $+43.4$ [$+37.1$, $+49.6$] \\
 & exceeds the canvas & 312 & 268 & 36.8 & 62.3 & $+25.5$ [$+21.2$, $+29.7$] \\
\addlinespace
OmniDocBench & all & 500 & 325 & 27.1 & 74.1 & $+47.0$ [$+42.9$, $+51.2$] \\
 & fits the canvas & 472 & 304 & 26.2 & 74.9 & $+48.7$ [$+44.5$, $+53.1$] \\
 & exceeds the canvas & 28 & 27 & 41.3 & 60.1 & $+18.9$ [$+7.2$, $+31.4$] \\
\addlinespace
Both & all & 1,000 & & 31.8 & 71.4 & $+39.6$ [$+37.2$, $+42.1$]$^\ast$ \\
\bottomrule
\end{tabular}

\end{table}

\section{Header flattening in full}\label{app:flatten}

The detector reads the rows above the first heavy rule (\texttt{\textbackslash midrule}, or the second
\texttt{\textbackslash hline}) as the header. A \texttt{\textbackslash cmidrule} does not end it. Each gold table gets
one header type from the commands before its first \texttt{\textbackslash midrule} or \texttt{\textbackslash bottomrule},
checked in the order \texttt{\textbackslash multicolumn}, \texttt{\textbackslash multirow}, \texttt{\textbackslash
cmidrule} only, and no span. The last column, headers of three or more rows, overlaps the others.

\begin{table}[H]
  \centering
  \caption{Header flattening for every run. Parsed: outputs with a heavy rule after the header. Multi-row: parsed tables
  whose gold header has two or more rows. The last three columns give flattened over multi-row tables by gold header
  type. On the 53 tables that B1, B8 and B2 all parse, they flatten 21, 37 and 48. On the 53 that B1p, B2p and B11 all
  parse, they flatten 22, 47 and 46.}
  \label{tab:flatten}
  \footnotesize
  \setlength{\tabcolsep}{3pt}
  \begin{tabular}{@{}llrrrrrr@{}}
\toprule
ID & Recipe & Parsed & Multi-row & Flattened & \texttt{\textbackslash multicolumn} & No span & $\geq 3$ rows \\
\midrule
\multicolumn{8}{@{}l}{\textit{A800 decodes}} \\
B1 & C1 & 206 & 57 & 23 (40.4\%) & 15/40 & 5/12 & 4/11 \\
B8 & C1 + gold length & 262 & 96 & 62 (64.6\%) & 46/77 & 12/15 & 10/19 \\
B2 & Capped & 291 & 108 & 94 (87.0\%) & 76/88 & 13/15 & 17/19 \\
\midrule
\multicolumn{8}{@{}l}{\textit{PRO 6000 decodes}} \\
B1p & C1 & 205 & 59 & 22 (37.3\%) & 15/44 & 5/12 & 5/13 \\
B2p & Capped (H800 run) & 291 & 108 & 97 (89.8\%) & 78/88 & 14/15 & 17/19 \\
B12 & Capped, seed 42 & 280 & 94 & 64 (68.1\%) & 44/74 & 15/15 & 16/18 \\
B11 & CDT, seed 42 & 283 & 100 & 80 (80.0\%) & 62/80 & 13/15 & 17/20 \\
CDT\_s1 & CDT, seed 1 & 255 & 89 & 29 (32.6\%) & 20/73 & 7/12 & 6/14 \\
CDT\_s2 & CDT, seed 2 & 273 & 89 & 25 (28.1\%) & 14/70 & 7/14 & 4/17 \\
LLB8 & Batch-8, seed 42 & 291 & 109 & 73 (67.0\%) & 57/89 & 11/15 & 16/21 \\
CAP\_s1 & Capped, seed 1 & 281 & 100 & 76 (76.0\%) & 58/80 & 13/15 & 11/17 \\
CAP\_s2 & Capped, seed 2 & 274 & 95 & 21 (22.1\%) & 13/78 & 6/12 & 3/16 \\
LLB8\_s1 & Batch-8, seed 1 & 298 & 112 & 103 (92.0\%) & 87/92 & 12/15 & 19/21 \\
LLB8\_s2 & Batch-8, seed 2 & 270 & 96 & 26 (27.1\%) & 14/79 & 9/14 & 7/21 \\
SOUP\_CDT & CDT soup & 289 & 104 & 33 (31.7\%) & 16/84 & 12/15 & 7/18 \\
SOUP\_CAP & Capped soup & 282 & 100 & 31 (31.0\%) & 16/80 & 10/15 & 8/19 \\
SOUP\_LLB8 & Batch-8 soup & 289 & 107 & 63 (58.9\%) & 47/87 & 12/15 & 9/20 \\
\bottomrule
\end{tabular}

\end{table}

\section{Case selection}\label{app:cases}

Each case was picked by a rule fixed before rendering.
\begin{itemize}
  \item Figure~\ref{fig:hero}: among the validation tables where the base fills the canvas, C1 stops at 1.5 times the
  gold length or later without filling, and \CDT{} seed 42 stops within 10\% of the gold end with the exact structure
  (14 tables), the one with the median gold length.
  \item Figure~\ref{fig:cases}a: among the off-distribution tables that fit the canvas, where C1 fills the canvas and the
  capped tail stops early with the exact structure (40 tables), the one with the median gold length.
  \item Figure~\ref{fig:cases}b: among the validation tables with a \texttt{\textbackslash multicolumn} header of two or
  more rows that both the capped run and \CDT{} seed 42 flatten, and where seed 42 writes fewer rows than the gold
  (39 tables), the shortest.
\end{itemize}

\section{Implementation and reproducibility details}\label{app:repro}

\take{Model and special tokens.} We use \texttt{GSAI-ML/LLaDA-V} (8B language backbone initialized from LLaDA-8B).
Special token IDs in our implementation are \texttt{MASK\_ID = 126336}, \texttt{EOT\_ID = 126348}
(\texttt{<|eot\_id|>}) and \texttt{EOS\_ID = 126081} (\texttt{<|endoftext|>}, which serves as padding after the answer).
Following the upstream decoder rule, forbidden control tokens \texttt{(126080, 126346, 126347)} are masked out at
uncommitted positions while \texttt{EOS\_ID = 126081} remains allowed (\texttt{--allow\_eos}) in both decoding and the
step-0 probe.

\take{Training configuration.} All fine-tuned runs train LoRA adapters ($r = 64$, $\alpha = 128$, dropout $0.05$) on
all language-model attention and MLP projections (\texttt{q,k,v,o,gate,up,down\_proj}), keeping the vision tower,
projector, embeddings, layer norms and output head frozen. Optimization uses AdamW for 500 steps at effective batch
size 8 in bf16 on a single GPU (base learning rate $10^{-5}$, cosine schedule), using $1/p$-weighted masked
cross-entropy normalized by the full response length (answer plus end token plus pad tail). For the capped long tail
(\texttt{pad\_weight\_k = 32}), the pad tail shares a total loss weight of $\min(n_{\text{pad}}, 32)$ and the
normalization denominator is $\ell + 1 + \min(n_{\text{pad}}, 32)$. Because step count is fixed across recipes while
mean pad length varies (32 for C1 vs.\ 761 for \CDT), total training tokens and relative content-token weights differ
across recipes.

\take{Step-0 probe and hazard definitions.} On an all-masked canvas $x = \texttt{[MASK]}^L$ ($L \in \{1{,}408, 2{,}048\}$),
we run a single forward pass with \texttt{cache=None} (full prompt-to-canvas attention, whereas decoding uses prefix
caching as an approximation) and compute per-position end mass
$m(q) = p_\theta(\texttt{<|eot\_id|>} \mid x, q) + p_\theta(\texttt{<|endoftext|>} \mid x, q)$. The predicted median
end is $q_{50} = \min\{q \in \{0, \dots, L-1\} : m(q) \ge 0.5\}$, or $L$ if no position reaches $0.5$. In
Figure~\ref{fig:readout}d, decodes reaching $s = L$ are treated as right-censored canvas exhaustions.

\take{Evaluation and data boundaries.} Off-distribution evaluation (Section~\ref{sec:e3}) is off-distribution with
respect to our task-specific fine-tuning split (not pretraining of LLaDA-V). Per-source intervals resample source
documents, while the pooled 1,000-table interval resamples tables. Source-stratified document resampling and exact
cross-source deduplication checks are planned alongside code and manifest release.

\end{document}